%% file: manuscript.tex
\pdfoutput=1
\documentclass[sigconf,nonacm]{acmart}
\ifdefined\pdfsuppressptexinfo\pdfsuppressptexinfo=15\relax\fi

\graphicspath{{figures/}}
\usepackage{multirow}

\begin{document}

\title{EHRDyn: A Benchmark for Offline Reinforcement Learning from EHRs with Complementary Simulators}

\providecommand{\correspondingauthor}{\authornote{Corresponding author.}}

\author{Yunsung Chung}
\email{ychung3@tulane.edu}
\affiliation{%
  \institution{Tulane University}
  \city{New~Orleans}
  \state{\allowbreak{}Louisiana}
  \country{USA}
}

\author{Han Feng}
\email{hfeng6@tulane.edu}
\affiliation{%
  \institution{Tulane University}
  \city{New~Orleans}
  \state{\allowbreak{}Louisiana}
  \country{USA}
}

\author{Nassir Marrouche}
\email{nmarrouche@tulane.edu}
\affiliation{%
  \institution{Tulane University}
  \city{New~Orleans}
  \state{\allowbreak{}Louisiana}
  \country{USA}
}

\author{Jihun Hamm}
\correspondingauthor
\email{jhamm3@tulane.edu}
\affiliation{%
  \institution{Tulane University}
  \city{New~Orleans}
  \state{\allowbreak{}Louisiana}
  \country{USA}
}

\renewcommand{\shortauthors}{Yunsung Chung, Han Feng, Nassir Marrouche, and Jihun Hamm}

\definecolor{ehrlink}{HTML}{1F4E9C}
\newcommand{\iconglobe}{\raisebox{-1.74211pt}{\includegraphics[width=7.73132pt,height=7.73132pt]{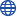}}}
\newcommand{\iconcode}{\raisebox{-2.28046pt}{\includegraphics[width=9.38718pt,height=8.80802pt]{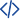}}}
\begin{teaserfigure}\centering\normalsize
\centerline{\href{https://ehrdyn.github.io}{\iconglobe\,\textcolor{ehrlink}{\textbf{Website \& Leaderboard}}}%
\hspace{1.2em}{\color{black!35}\textbar}\hspace{1.2em}%
\href{https://github.com/cys1102/ehrdyn}{\iconcode\,\textcolor{ehrlink}{\textbf{Code}}}}\vspace{2pt}
\Description{Links to the EHRDyn website, leaderboard and code repository.}
\end{teaserfigure}

\begin{abstract}
Electronic health records show how well a model predicts what followed a treatment. A policy that uses the model may choose a different treatment whose outcome the record leaves unknown. EHRDyn tests whether forecast accuracy and estimates from logged decisions identify better policies in offline reinforcement learning. We pair five intensive care tasks from MIMIC-IV with two simulator families on the same four-hour decision schedule. In simulators fitted to records, we vary how strongly actions influence subsequent measurements. In controlled environments we can give a planner the true dynamics while keeping its search fixed. Among four models, a Gaussian ensemble had the lowest one-step forecast error in all 40 public controlled environments. Yet with the same planner, the policy using the ensemble earned the highest cumulative reward (return) outright in only 11 of 40. Choosing a model by one-step error yielded nearly the same mean return as choosing one at random. We checked return estimates from decisions logged under another policy against independent runs in simulation. In public controlled environments and default fitted simulators, fitted Q evaluation (FQE) led on ranking while a different estimator had the lowest normalized return error. In default fitted simulators most returns were close, and FQE ranked 53.5\% of pairs correctly, near chance. Its nominal 90\% intervals covered just 11.2\% of reference returns in public controlled environments and 2.8\% in default fitted simulators. We release task constructors, 21 baselines, six off-policy estimators and public environments requiring no clinical credentials.
\end{abstract}



\maketitle

\begin{figure*}[t]
\centering

\includegraphics[width=473.96486pt,height=151.93776pt]{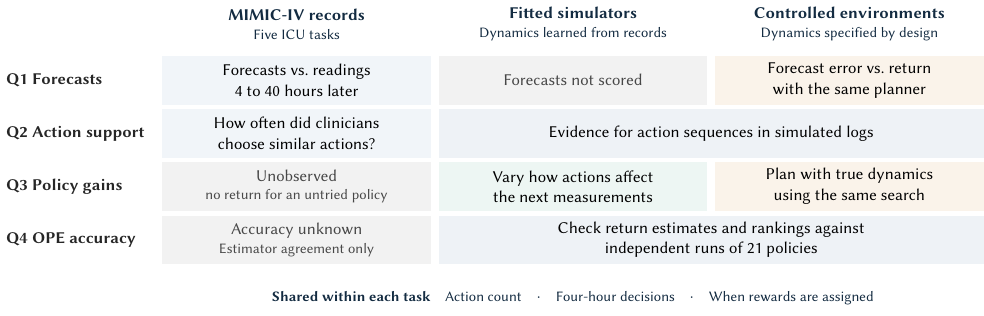}
\caption{EHRDyn evaluation across clinical records and two simulator families.}
{\footnotesize\raggedright\noindent Gray cells mark unavailable tests. For Q2 we report action support in clinical records. For Q3 we measure gains over the best fixed policy in each setting, using the behavior policy at default and weaker fitted settings, supported random at stronger fitted settings and minimum action in controlled environments (Section~\ref{sec:references-metrics}). The 40 public and 10 fresh controlled environments also provide a fully observed upper bound. For Q4 only simulation lets us check estimates against independent runs of the policies being evaluated.\par}
\Description{Records let researchers compare forecasts with observations and check which actions clinicians took. Fitted simulators allow changes in how measurements respond to actions. Controlled environments specify the true dynamics. Gains use behavior at default and weaker fitted settings, supported random at stronger settings and minimum action in controlled environments. Both let researchers measure policy returns and verify estimates made from logs.}
\label{fig:overview}
\end{figure*}

\begin{table*}[t]
\centering
\caption{Forecast and policy evaluations in prior studies and EHRDyn.}
{\footnotesize\raggedright\noindent A check mark in the last column means that the study scores OPE estimates against returns from direct runs. A dash denotes no such result identified in the cited experiments. POPCORN's ICU forecasts and synthetic sepsis runs use different tasks. EHR-MPC reports importance sampling and simulated returns in parallel. EHRDyn tests ranking accuracy in both simulator families.\par}
\label{tab:external-benchmark-context}
\centering\footnotesize\setlength{\aboverulesep}{1.5pt}\setlength{\belowrulesep}{1.5pt}
\setlength{\tabcolsep}{2pt}
\renewcommand{\arraystretch}{1.0}
\begin{tabular*}{\linewidth}{@{\extracolsep{\fill}}llllll@{}}
\toprule
\textbf{Study} & \textbf{Domain} & \shortstack[l]{\textbf{EHR forecast}\\\textbf{check}} & \shortstack[l]{\textbf{EHR-fitted}\\\textbf{policy runs}} & \shortstack[l]{\textbf{Synthetic}\\\textbf{policy runs}} & \shortstack[l]{\textbf{OPE check}\\\textbf{(\checkmark{} direct runs)}} \\
\midrule
EpiCare \cite{hargrave2024epicare} & Treatment regimes & --- & --- & Procedural tasks & \checkmark\ Return error \\
DTR-Bench \cite{luo2024dtrbench} & Treatment regimes & --- & --- & Four simulators & --- \\
\midrule
POPCORN \cite{futoma2020popcorn} & ICU hypotension & 12-hour forecasts & --- & Sepsis, toy tasks & ICU support \\
medDreamer \cite{xu2026meddreamer} & Sepsis, ventilation & --- & Latent rollouts & --- & Logged estimates \\
EHR-MPC \cite{pickard2026ehr} & Sepsis & Future tokens & Digital twin & --- & Parallel estimates \\
\midrule
DOPE \cite{fu2021benchmarks} & Control & --- & --- & Control tasks & \checkmark\ Error, regret \\
Voloshin et al. \cite{voloshin2019empirical} & Control, games & --- & --- & Simulated tasks & \checkmark\ Value error \\
\midrule
\textbf{EHRDyn} & Five ICU tasks & Measurements & Fitted dynamics & True dynamics & \checkmark\ Both families \\
\bottomrule
\end{tabular*}
\end{table*}

\section{Introduction}

A patient with sepsis still has low blood pressure after fluids. The clinician starts a vasopressor to raise it. We can use the electronic health record (EHR) up to that decision to forecast blood pressure after treatment and check it against readings in the next four-hour window. What would the patient's blood pressure be four hours later if the clinician waited?

A planner uses a model to compare the likely consequences of starting the drug now with those of waiting. Two models can agree on blood pressure after treatment and disagree enough about waiting to change the decision. Each model paired with the planner defines a policy for choosing an action given the patient's history. In offline reinforcement learning (RL), we rely on past decisions and outcomes \cite{komorowski2018artificial,kondrup2023towards,luo2024reinforcement}, but this patient's readings after treatment cannot resolve the models' disagreement about waiting.

A policy that waits now can still start the drug four hours later, so comparing policies requires following their decisions beyond the next reading. We score each policy by its \emph{return}, the rewards it accumulates over an \emph{episode} of decisions and observations for one patient. Off-policy evaluation (OPE) uses episodes recorded under one policy to estimate the return another policy would earn \cite{thomas2016data,jiang2016doubly,voloshin2019empirical}.

Both starting a vasopressor and waiting may be common, while few episodes follow a particular rule for when to wait and when to start. One OPE method, importance sampling, divides the probability of each recorded action under the new policy by its probability under the policy that generated the record. Multiplying these ratios across decisions can concentrate most of the weight on a few episodes.

Independent policy runs in simulation give us reference returns for checking estimates from logs. Existing benchmarks offer synthetic healthcare tasks \cite{hargrave2024epicare,luo2024dtrbench} or models fitted to clinical records \cite{xu2026meddreamer,pickard2026ehr}. Switching benchmarks can change the decision itself. Waiting an hour before reconsidering a vasopressor is a different choice from waiting four. To compare what different simulators tell us about waiting, we need to keep the decision schedule fixed.

EHRDyn pairs each clinical task with fitted and controlled simulators on the same four-hour schedule. We test whether better forecasts yield better policies and whether estimates from logs recover the ranking we observe in simulation (Figure~\ref{fig:overview}).

Public environments require no clinical credentials, and MIMIC-IV users can reconstruct all five tasks. We release task constructors, a command-line tool, 21 baselines and six OPE estimators, with separate random seeds reserved for evaluating leaderboard submissions beyond the public set.\looseness=-1

\par\noindent\textbf{Contributions.}\nopagebreak[4]
\begin{itemize}\setlength{\itemsep}{0pt}
\item \textbf{Evidence in the records.} The five intensive care unit (ICU) tasks from MIMIC-IV \cite{johnson2023mimic,PhysioNet-mimiciv-3.1,pollard_physionet_2026} share action counts, four-hour intervals and reward timing with their simulated counterparts. To assess support for action sequences (Q2), we took each task's median effective sample fraction across policies other than behavior. This gave about 3 to 11 effective episodes per 10,000 recorded episodes.\looseness=-1
\item \textbf{What forecasts add.} Among four models, the Gaussian ensemble forecast the next observation most accurately in all 40 public controlled environments. With the same four-step planner, its policy earned the highest return outright in only 11 of 40 (Q1). We also tested how much a learned forecast adds over repeating the last observation under the same search (Q3).
\item \textbf{Policy rankings.} Importance sampling (IS) and doubly robust (DR) estimation agreed most closely when ranking 11 policies in clinical records (median Kendall $\tau_b=0.89$ across tasks). We checked accuracy against independent runs of 21 policies in public controlled environments (Q4). IS and DR each correctly ordered fewer than half the 285 pairs at least four standard errors apart. The standard errors assume a hypothetical budget of 256 episodes per policy, the size of one OPE log.\looseness=-1
\end{itemize}

\section{Related Work}
\label{sec:related-benchmarks}

Offline RL benchmarks obtain reference returns by running policies directly \cite{fu2020d4rl,gulcehre2020rl}, as EpiCare and DTR-Bench do on synthetic healthcare tasks \cite{hargrave2024epicare,luo2024dtrbench}. To check a forecast against a patient's next blood pressure reading, we also need clinical records on the same decision schedule.\looseness=-1

Clinical records can also inform forecasts well beyond the next decision. An intervention-aware world model uses events after atrial fibrillation ablation to predict recurrence risk \cite{chung2026intervention}. In intensive care, medDreamer trains policies on real and imagined trajectories \cite{xu2026meddreamer}, while EHR-MPC compares treatment options in a digital twin \cite{pickard2026ehr}.\looseness=-1

A simulator can generate many trajectories for an action that clinicians rarely chose, but few comparable cases may be available to check those predictions. POPCORN examines forecast accuracy and action support in ICU hypotension \cite{futoma2020popcorn}, and we measure how much support remains over an entire sequence of decisions.\looseness=-1

Because two estimators can agree on the wrong ranking, checking accuracy requires a reference. DOPE and Voloshin et al. compare estimates with returns from direct runs \cite{fu2021benchmarks,voloshin2019empirical}. We check rankings in both simulator families on the ICU tasks used to measure forecast error and action support (Table~\ref{tab:external-benchmark-context}).\looseness=-1

\section{Benchmark Design}

\subsection{Shared ICU Tasks}

The five tasks span two to 25 actions (Table~\ref{tab:tasks}). Sepsis and shock score the same 25 fluid and vasopressor combinations differently. Sepsis uses a mortality proxy for a single terminal reward at the end of the episode, whereas shock assigns a per-step reward based on mean arterial pressure relative to 65 mmHg whenever a reading is available in the next four-hour window.\looseness=-1

Respiratory support pairs two ventilator settings and heart failure has a binary diuretic decision. For acute kidney injury (AKI), the simulated policy chooses among four joint labels based on recorded indicators for diuretic use and renal replacement therapy.\looseness=-1

We adapt the AI Clinician task for sepsis \cite{singer2016third,komorowski2018artificial} and draw on published definitions and targets for the remaining tasks \cite{xu2026meddreamer,o2017bts,khwaja2012kdigo,heidenreich20222022,felker2011diuretic}.\looseness=-1

We forecast the next measurements from the proposed action, the previous action and available readings, including their timing and missingness. Inputs exclude later measurements, indicators of future testing, outcomes and diagnoses derived from the full stay.\looseness=-1

\begin{table*}[t]
\centering
\caption{Five MIMIC-IV ICU tasks with decisions every four hours.}
{\footnotesize\raggedright\noindent $K$ counts actions. For terminal tasks the reward is $+1$ for no recorded death and $-1$ for recorded death. Appendix~\ref{app:task-contracts} gives entry criteria, observation windows and alternative rewards.\par}
\label{tab:tasks}
\footnotesize
\setlength{\tabcolsep}{3pt}
\renewcommand{\arraystretch}{1.0}
\begin{tabular}{@{}lrrrp{174.1798pt}p{2.9cm}rp{3.1cm}@{}}
\toprule
& \multicolumn{3}{c}{Cohort size} & & \multicolumn{2}{c}{Action space} & \\
\cmidrule(lr){2-4}\cmidrule(lr){6-7}
Task & Subjects & Episodes & Decisions & \raggedright Task entry criterion & \raggedright Action & $K$ & \raggedright Primary reward \tabularnewline
\midrule
Sepsis & 21,072 & 25,304 & 202,025 & \raggedright Suspected infection with SOFA proxy $\geq 2$ & \raggedright Fluid $\times$ vasopressor ($5\times5$) & 25 & \raggedright Terminal death proxy \tabularnewline
\addlinespace[1pt]
Respiratory & 20,604 & 23,928 & 139,185 & \raggedright First structured ventilation or respiratory support event & \raggedright PEEP $\times$ FiO$_2$ ($5\times5$) & 25 & \raggedright Next step: $+1$ per target met, $-0.5$ per target missed \tabularnewline
\addlinespace[1pt]
Shock & 41,585 & 55,161 & 430,720 & \raggedright Sustained hypotension or vasopressor start & \raggedright Fluid $\times$ vasopressor ($5\times5$) & 25 & \raggedright $\operatorname{clip}((\mathrm{MAP}_{t+1}-65)/25,-1,1)$ \tabularnewline
\addlinespace[1pt]
AKI & 19,403 & 25,037 & 214,356 & \raggedright Qualifying creatinine rise or RRT start & \raggedright Diuretic $\times$ RRT context ($2\times2$) & 4 & \raggedright Terminal death proxy \tabularnewline
\addlinespace[1pt]
Heart failure & 25,826 & 29,665 & 233,986 & \raggedright First diuretic or vasodilator event & \raggedright Diuretic (none or any) & 2 & \raggedright Terminal death proxy \tabularnewline
\bottomrule
\end{tabular}
\par\smallskip
\begin{minipage}{\linewidth}
All tasks use adult ICU stays. SOFA denotes Sequential Organ Failure Assessment. Respiratory targets are oxygen saturation of 94--98\% and mean arterial pressure (MAP) of 70--80 mmHg. PEEP denotes positive end-expiratory pressure and FiO$_2$ the inspired oxygen fraction. RRT records renal replacement therapy during the interval. AKI uses approximate KDIGO criteria without urine output.
\end{minipage}
\Description{The first three tasks each have 25 actions. Acute kidney injury has four and heart failure has two. Respiratory support and shock use next-step rewards.}
\end{table*}

\subsection{Fitted Simulators}

For each task, we fit a Gaussian recurrent model to individual ICU trajectories to predict changes in measurements from the patient history and proposed action. We freeze the model before generating episodes. At each step the simulator uses its prediction to generate new measurements, which become part of the history for the next decision.\looseness=-1

Actions affect return through both the measurement updates and the reward model. For example, a change in blood pressure can influence the policy's decision four hours later. The reward model also takes the action directly, so actions with identical forecasts can earn different rewards.\looseness=-1

For a continuous measurement, the standardized update before applying feature bounds is
\[
z_{t+1}=w_c C_t+w_l D_t+\sqrt{1-w_c^2-w_l^2}\,\eta_t.
\]
Here $C_t$ is the standardized current reading clipped to $[-4,4]$, $D_t$ is the centered $\tanh$ of the standardized predicted change, and $\eta_t$ is calibrated noise. The weight $w_c$ controls how much of the current reading carries over. If two actions predict different changes, $w_l$ determines how far apart those predictions move the next measurement. Increasing either weight reduces the noise multiplier. We chose the default $(0.55,0.20)$ for stable repeated updates. Appendix~\ref{sec:ehr-fitted-simulator} gives the full expression.

To calibrate two alternatives per task, we used clinical records to regress the standardized next measurement on $C_t$ and $D_t$. The slopes describe associations, while the weights govern updates with noise and clipping. We repeated the regression on simulated measurements for each weight pair on a grid and chose the pair that best reproduced both slopes.\looseness=-1

Centering each feature within episodes removes baseline differences, such as one patient's consistently higher blood pressure, while pooling retains them. After centering, the best match for every task was at the minimum of the $w_c$ grid (0.35--0.95), with $w_l$ between 0.10 and 0.20 (weaker setting). Matching pooled slopes gave the stronger setting, with $w_c=0.85$ and $w_l=0.40$ except in AKI, where $w_l=0.30$. The labels describe the weight on predicted change, but carryover also rises and noise falls, so the comparison cannot isolate action sensitivity.\looseness=-1

\subsection{Controlled Environments}
\label{sec:controlled-environments}

A planner can earn a low return because its forecasts are inaccurate or its search misses a better sequence. In controlled environments we can supply the true dynamics and keep the search budget fixed. The planner must still infer the state from observations.\looseness=-1

The simulator tracks severity (0--4) and a hidden subtype fixed throughout the episode. For each combination we specify a target action. Choosing an action closer to the target makes a decrease in severity more likely, but the planner must weigh that benefit against treatment burden, toxicity and switching costs. In all five designs $\rho=2.4$ scales how strongly the current and previous actions' proximity to the target affects the next state.\looseness=-1

The policy sees noisy measurements, their timing and missingness, and past actions. At severity 2 in heart failure, similar readings can come from subtype 0 (target action 0) or subtype 2 (target action 1). Even a planner that knows the true dynamics (the \emph{oracle}) must infer severity and subtype from the observed history. The \emph{fully observed optimum} has access to both. We compute its return by backward induction, working from the final decision back to the first.

Each design is calibrated to aggregate features of the records including action frequencies, missingness and episode length (Appendix~\ref{sec:pomdp-family}). Varying the parameters of each design gives eight public environments per task (40 total). Two fresh draws per task (10 total) test performance beyond the public set, and we reserve another 40 for the leaderboard.

\begin{figure*}[t]
\centering
\includegraphics[trim=0 4bp 0 4bp,clip,width=0.96\linewidth]{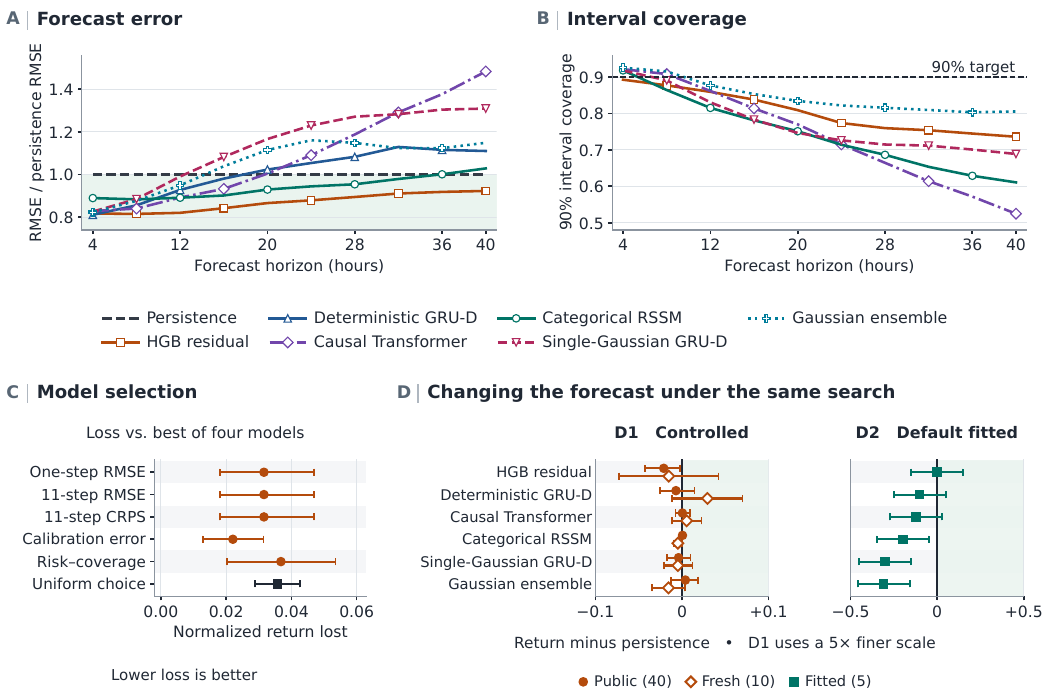}
\caption{Forecasts and planning.}
{\footnotesize\raggedright\noindent A and B show median relative RMSE and 90\% interval coverage across five EHR validation tasks. B includes the five probabilistic models. C shows normalized return lost against the best of four models in each of 40 public environments. Selection uses a uniform draw, validation RMSE, CRPS, calibration error (mean absolute coverage gap at 50\%, 80\%, 90\% and 95\% at the final step) or risk-coverage. For risk-coverage we retain episodes with the lowest final-step mean predictive spread first. We integrate final-step RMSE over the fraction retained (10\% to 100\%). D$^{\dagger}$ compares forecasts with persistence under the same four-step search. Green shading favors the model over persistence. D1 uses a fivefold finer scale than D2. The D1 interval for the ensemble spans zero and establishes neither superiority nor equivalence. Bars give 95\% intervals from environment bootstraps within design (C, D1) or unpaired Monte Carlo runs across five fitted tasks (D2), excluding training-seed variation.\par}
\Description{The panels compare forecasting and planning. Forecast errors relative to persistence generally increase with horizon and predictive intervals lose coverage. Selecting a model by one-step error and selecting at random have similar mean losses. D1 uses a fivefold finer scale than D2. Intervals for planner gains over persistence include zero or lie below it.}
\label{fig:uncertainty-overview}

\end{figure*}

\section{Experimental Protocol}

\subsection{Data and Evaluation Splits}
\label{sec:splits}

The patient-level split in MIMIC-IV assigns 70\% of patients to training for preprocessing, action definitions, support and model fitting. We use 15\% for model selection and forecast evaluation (validation) and the remaining 15\% for checks of clinician action probabilities, behavior cloning, episode support and OPE agreement (development-validation). All three splits contributed to development.\looseness=-1

In simulation, validation returns guide model and checkpoint selection after training on simulated episodes. We freeze policies before comparing estimates from logs with independent runs (Table~\ref{tab:budget}).

\subsection{Models and Policies}
\label{sec:planners-policies}

The 21 baselines comprise seven planners, four fixed policies, seven model-free policies learned directly from logs and three Dreamer agents trained on experience generated by a model. Six planners use world models that learn to forecast changes in measurements. The seventh repeats the last observation for every action (\emph{persistence}). It can still distinguish actions by cost, providing a baseline for what the search achieves without a learned forecast.

\textbf{Forecasts (Q1, Q3).} We compare five selection criteria (Figure~\ref{fig:uncertainty-overview}C) on four models that predict both values and uncertainty. These are a causal Transformer with Gaussian outputs \cite{vaswani2017attention}, a categorical recurrent state-space model (RSSM) \cite{hafner2023mastering}, a single Gaussian GRU-D and an ensemble of Gaussian GRU-D models. The planning comparison also includes deterministic GRU-D \cite{che2018recurrent}, which predicts a point, and histogram gradient boosting (HGB), which predicts changes and estimates spread separately from training residuals.\looseness=-1

\textbf{Fixed policies.} Minimum and maximum action choose the least and most intensive actions. Behavior uses logging probabilities in simulation and a clinician model fitted to training patients in EHR checks. Supported random draws uniformly from eligible actions. In controlled environments, eligible actions are those observed in the training records. In fitted simulators, we include an action if the behavior model assigns it a probability above $10^{-8}$ initially or in at least one row of its action transition table. For retrospective EHR checks, we determine eligibility separately for three severity groups defined from training data (Appendix~\ref{app:experiment-settings}).\looseness=-1

\textbf{Model-free policies.} We use behavior cloning, BCQ, CQL, IQL, Decision Transformer, discrete XQL and a count-blend adapter \cite{fujimoto2019off,kumar2020conservative,kostrikov2022implicit,chen2021decision,garg2023extreme,laroche2019safe}. The adapter blends behavior and CQL action probabilities, giving CQL more weight as the training count for that action across states rises, then renormalizes over support.\looseness=-1

\textbf{Dreamer.} We adapt V1--V3 to discrete actions \cite{hafner2019dream,hafner2020mastering,hafner2023mastering}.\looseness=-1

\begin{table}[t]
\centering
\caption{Reference policies and independent runs.}
\label{tab:ref-guide}
\footnotesize\setlength{\aboverulesep}{1.5pt}\setlength{\belowrulesep}{1.5pt}
\setlength{\tabcolsep}{2pt}
\begin{tabular}{@{}l p{167.49768pt}@{}}
\toprule
\textbf{Reference} & \raggedright \textbf{Role in the benchmark} \tabularnewline
\midrule
Best fixed policy & \raggedright Sets zero gain in each setting. \tabularnewline
Persistence planner & \raggedright Uses the same search without learned forecasts. \tabularnewline
Oracle planner & \raggedright Uses true dynamics but infers hidden state. \tabularnewline
Decoded-state rule & \raggedright Chooses a target action without search. \tabularnewline
Fully observed optimum & \raggedright Bounds return with the hidden state visible. \tabularnewline
Independent runs & \raggedright Supply reference returns for OPE. \tabularnewline

\bottomrule
\end{tabular}
\Description{The first five references help interpret policy gains. Direct policy runs provide reference returns for OPE.}
\end{table}

\begin{table}[t]
\centering\footnotesize\setlength{\aboverulesep}{1.5pt}\setlength{\belowrulesep}{1.5pt}
\caption{Simulation budgets per task or environment. Direct runs supply reference returns. Validation logs and penalty tuning rollouts are separate.}
\label{tab:budget}
\setlength{\tabcolsep}{2pt}
\begin{tabular*}{\linewidth}{@{\extracolsep{\fill}}lrr@{}}
\toprule
\textbf{Budget} & \textbf{Fitted} & \textbf{Controlled} \\
\midrule
Training log episodes & 4,096 & 128 \\
Validation log episodes & 2,048 & 256 \\
Training seeds & 3 & 3 \\
Direct episodes per policy & $2\times16{,}384$ & 4,096--65,536 \\
OPE logs & 64 & 64 \\
Episodes per log & 256 & 256 \\
\bottomrule
\end{tabular*}
\par\smallskip
\begin{minipage}{\linewidth}
\footnotesize We pool both fitted batches. In controlled environments XQL and Dreamer use 65,536 episodes. For the other policies we double the budget from 4,096 until all precision checks pass or we reach 65,536 (Appendix~\ref{app:experiment-settings}). Model selection uses separate episodes (Section~\ref{sec:forecast-policy}).
\end{minipage}
\Description{Training and validation sets are larger in fitted simulators. The OPE log budget is the same in both families.}
\end{table}

\begin{figure*}[t]
\centering
\includegraphics[trim=0 6bp 0 1bp,clip,width=1.00\textwidth]{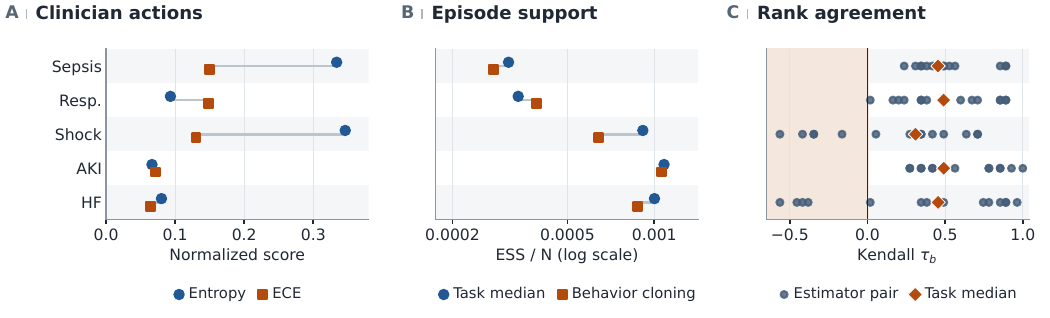}
\caption{Record coverage and ranking agreement across five EHR tasks.}
{\footnotesize\raggedright\noindent (A) Normalized entropy and expected calibration error (ECE) of clinician action probabilities on development-validation data. Lower values indicate more concentrated probabilities and smaller calibration errors, respectively. (B) Full-episode $\mathrm{ESS}/N$ on a log scale for behavior cloning and the median across policies other than behavior. We cap each target-to-behavior probability ratio at 20 before multiplying across decisions. (C) Each dot compares two of six estimators by Kendall $\tau_b$ after averaging over seeds. The 11 policies comprise four fixed policies, six model-free policies (excluding XQL) and the record-based tertile rule. Diamonds mark task medians over all 15 pairs. Agreement ranges from $-1$ for opposite rankings to 1 for identical rankings.\par}
\Description{Three aligned plots show the five ICU tasks. Action probabilities are most concentrated in respiratory support, acute kidney injury and heart failure. Median effective sample size after weighting is about one thousandth of the episode count or less. Some pairs of estimators have negative rank correlations in shock and heart failure.}
\label{fig:retrospective-ope-diagnostics}
\end{figure*}
\subsection{Planning and Reference Policies}
\label{sec:planning}

To measure what a learned forecast adds, we give all seven planners the same four-step search and budget. Scoring sequences by predicted return lets the planner account for the option to treat after waiting. We compute an action table in advance so that the policy can respond to new observations without repeating the search.

For each entry, the planner samples 64 sequences and uses the eight highest-scoring sequences to update the action probabilities at each step. After three rounds of this cross-entropy method \cite{de2005tutorial}, it stores the most probable first action under the final distribution.

\textbf{Uncertain forecasts.} To discourage reliance on uncertain predictions in controlled environments, we subtract $\lambda$ times the mean transformed uncertainty across steps and features from each sequence's predicted return. At $\lambda=0$ the score is unchanged. We choose the transformation and weight on 1,024 separate validation rollouts (Appendix~\ref{app:experiment-settings}).\looseness=-1

\textbf{Controlled environments.} All seven planners receive the history decoder and reward and termination functions. Model-free policies and Dreamer learn without these inputs. At execution the decoder infers severity and subtype from observations, time since measurement and past actions. The policy looks up an action using the smoothed, rounded estimates and the previous action.

During search the model predicts measurements, but the reward depends on severity. The planner converts the predictions back to severity (Appendix~\ref{app:experiment-settings}). Immediate rewards use pre-action severity. Terminal rewards use post-action severity and enter the score in proportion to the probability of termination.

\textbf{Fitted simulators.} Planners score sequences with a histogram gradient boosting reward predictor trained on all valid simulated training steps. During policy runs the simulator's own reward model assigns rewards. To reuse the search across similar observations, we cluster standardized observations from 2,048 separate simulated episodes into 16 groups. The policy retrieves the action stored for the nearest cluster center (Appendix~\ref{app:experiment-settings}).

Three controlled references fall outside the 21 baselines (Table~\ref{tab:ref-guide}). The oracle uses the same decoder and search. The decoded-state rule takes the inferred state's target action, assuming subtype zero in heart failure. The optimum sees the hidden state.

\subsection{Evaluation Metrics}
\label{sec:references-metrics}

\textbf{Forecast error (Q1).} We follow the recorded actions for up to 40 hours, feeding each prediction back in place of the next reading. Root mean squared error (RMSE) scores point forecasts on normalized measurements, while the continuous ranked probability score (CRPS) evaluates the full predictive distribution. Lower is better for both. Coverage measures how often intervals contain the observation \cite{guo2017calibration,kuleshov2018accurate}.\looseness=-1

\textbf{Action support (Q2).} For each recorded action we divide the probability that the policy under evaluation would choose it by the probability assigned by the policy that generated the record. The denominator comes from a model fitted to training patients or from known probabilities in simulation. Multiplying these ratios, each capped at 20, gives episode weight $w_i$. When few episodes carry most of the weight, the effective sample size is small relative to the $N$ episodes. We report $\mathrm{ESS}/N=(\sum_i w_i)^2/(N\sum_i w_i^2)$.\looseness=-1

\textbf{Normalized return (Q3).} We measure return $R$ (discount 0.99) on independent simulator runs \cite{fu2021benchmarks,voloshin2019empirical,tang2021model}. To compare returns across tasks with different reward units, we map the lowest fixed-policy return $R_{\min}$ to zero and the highest $R_{\max}$ to one within each task or environment.\looseness=-1
\[\widetilde R(\pi)=\frac{R(\pi)-R_{\min}}{R_{\max}-R_{\min}}.\]

\textbf{Gain (Q3).} We subtract the score of the fixed policy $b$ with the highest mean normalized return in that setting, $G(\pi)=\widetilde R(\pi)-\widetilde R(b)$ (Table~\ref{tab:policy-gains} and Appendix Table~\ref{tab:fitted-settings}).\looseness=-1

\begin{samepage}For example, under the default fitted settings, behavior has the highest mean normalized return across the five tasks, so we use it as the reference even on tasks where another rule does better. In respiratory support, supported random scores 1 and behavior scores 0.281. The gain for supported random on that task is therefore $1-0.281=0.719$, although its mean gain across all five tasks is $-0.0242$.\par\end{samepage}

We compute 95\% intervals after averaging over training seeds, so the intervals exclude training-seed variation. The controlled intervals use resampling of environments within each design, while the fitted intervals reflect only variation across simulator runs on the five tasks.

\textbf{Estimator accuracy (Q4).} Against direct runs of 21 policies, we measure mean absolute error in units of the fixed-policy range (NMAE), coverage of 90\% intervals and how often the estimator ranks the better policy first. Of 210 pairs per log we omit ties in measured return and count tied estimates as incorrect (Appendix~\ref{app:ope-details}). In records we check agreement on 11 policies.\looseness=-1

Importance sampling (IS) reweights episodes. Weighted IS (WIS) normalizes across episodes, while consistent weighted per-decision IS (CWPDIS) normalizes at each step. Fitted Q evaluation (FQE) learns from logs how much return to expect after an action under the target policy. Doubly robust estimation (DR) and weighted DR (WDR) combine predictions with corrections based on action probabilities \cite{thomas2016data,jiang2016doubly,hao2021bootstrapping}.\looseness=-1

\textbf{Analysis scope.} A dagger ($\dagger$) marks post hoc analyses of model selection by simulated return, comparisons with persistence, search sensitivity and FQE error decomposition.\looseness=-1

\begin{table*}[t]
\caption{Mean gains over each column's best fixed policy, scaled by the fixed-policy return range within each task or environment.}
{\footnotesize\raggedright\noindent Bold marks positive lower bounds before rounding. The 95\% intervals use within-design bootstraps or unpaired fitted Monte Carlo runs, excluding training-seed variation. Dashes mark unavailable comparisons.\par}
\label{tab:policy-gains}
\centering\footnotesize\setlength{\aboverulesep}{1.5pt}\setlength{\belowrulesep}{1.5pt}
\renewcommand{\arraystretch}{1.0}
\setlength{\tabcolsep}{1.0pt}
\begin{tabular*}{\textwidth}{@{\extracolsep{\fill}}llrrrr@{}}
\toprule
& & \multicolumn{2}{c}{\textbf{Controlled environments}} & \multicolumn{2}{c}{\textbf{Fitted simulators}} \\
\cmidrule(lr){3-4}\cmidrule(l){5-6}
\multicolumn{2}{@{}l}{\textbf{Method}} & \multicolumn{1}{c}{Public (40)} & \multicolumn{1}{c}{Fresh seeds (10)} & \multicolumn{1}{c}{Default (5 tasks)} & \multicolumn{1}{c}{Stronger effects (5 tasks)} \\
\multicolumn{2}{@{}l}{\textbf{Best fixed policy (0)}} & \multicolumn{1}{c}{\textbf{Minimum action}} & \multicolumn{1}{c}{\textbf{Minimum action}} & \multicolumn{1}{c}{\textbf{Behavior}} & \multicolumn{1}{c}{\textbf{Supported random}} \\
\multicolumn{2}{@{}l}{\textit{Planner inputs}} & \multicolumn{2}{c}{\footnotesize Reward and termination functions, history decoder} & \multicolumn{2}{c}{\footnotesize Learned reward model and context encoder} \\
\midrule

\multirow{7}{*}{\shortstack[l]{\textbf{Planners}\\\textbf{with the}\\\textbf{same search}}} & Persistence & \textbf{0.0906}\, {\footnotesize [\phantom{\textminus{}}0.083, \phantom{\textminus{}}0.098]} & \textbf{0.1020}\, {\footnotesize [\phantom{\textminus{}}0.087, \phantom{\textminus{}}0.116]} & 0.1470\, {\footnotesize [\textminus{}0.003, \phantom{\textminus{}}0.297]} & \textbf{0.1488}\, {\footnotesize [\phantom{\textminus{}}0.064, \phantom{\textminus{}}0.234]} \\

 & Gaussian ensemble & \textbf{0.0946}\, {\footnotesize [\phantom{\textminus{}}0.077, \phantom{\textminus{}}0.111]} & \textbf{0.0865}\, {\footnotesize [\phantom{\textminus{}}0.061, \phantom{\textminus{}}0.112]} & \textminus{}0.1615\, {\footnotesize [\textminus{}0.312, \textminus{}0.011]} & \textbf{0.4016}\, {\footnotesize [\phantom{\textminus{}}0.317, \phantom{\textminus{}}0.487]} \\
 & Categorical RSSM & \textbf{0.0912}\, {\footnotesize [\phantom{\textminus{}}0.085, \phantom{\textminus{}}0.098]} & \textbf{0.0973}\, {\footnotesize [\phantom{\textminus{}}0.085, \phantom{\textminus{}}0.109]} & \textminus{}0.0512\, {\footnotesize [\textminus{}0.201, \phantom{\textminus{}}0.098]} & \textbf{0.2705}\, {\footnotesize [\phantom{\textminus{}}0.186, \phantom{\textminus{}}0.355]} \\
 & Causal Transformer & \textbf{0.0911}\, {\footnotesize [\phantom{\textminus{}}0.083, \phantom{\textminus{}}0.100]} & \textbf{0.1074}\, {\footnotesize [\phantom{\textminus{}}0.096, \phantom{\textminus{}}0.119]} & 0.0246\, {\footnotesize [\textminus{}0.125, \phantom{\textminus{}}0.174]} & \textbf{0.4476}\, {\footnotesize [\phantom{\textminus{}}0.363, \phantom{\textminus{}}0.532]} \\
 & Single-Gaussian GRU-D & \textbf{0.0867}\, {\footnotesize [\phantom{\textminus{}}0.073, \phantom{\textminus{}}0.102]} & \textbf{0.0974}\, {\footnotesize [\phantom{\textminus{}}0.083, \phantom{\textminus{}}0.112]} & \textminus{}0.1542\, {\footnotesize [\textminus{}0.304, \textminus{}0.004]} & \textbf{0.4483}\, {\footnotesize [\phantom{\textminus{}}0.364, \phantom{\textminus{}}0.533]} \\
 & Deterministic GRU-D & \textbf{0.0837}\, {\footnotesize [\phantom{\textminus{}}0.065, \phantom{\textminus{}}0.106]} & \textbf{0.1314}\, {\footnotesize [\phantom{\textminus{}}0.103, \phantom{\textminus{}}0.160]} & 0.0462\, {\footnotesize [\textminus{}0.104, \phantom{\textminus{}}0.196]} & \textbf{0.3235}\, {\footnotesize [\phantom{\textminus{}}0.239, \phantom{\textminus{}}0.408]} \\
 & HGB residual & \textbf{0.0696}\, {\footnotesize [\phantom{\textminus{}}0.047, \phantom{\textminus{}}0.089]} & \textbf{0.0868}\, {\footnotesize [\phantom{\textminus{}}0.037, \phantom{\textminus{}}0.137]} & 0.1461\, {\footnotesize [\textminus{}0.003, \phantom{\textminus{}}0.296]} & \textbf{0.3434}\, {\footnotesize [\phantom{\textminus{}}0.259, \phantom{\textminus{}}0.428]} \\
\midrule

\multirow{3}{*}{\shortstack[l]{\textbf{Controlled}\\\textbf{references}}} & Oracle planner & \textbf{0.3176}\, {\footnotesize [\phantom{\textminus{}}0.304, \phantom{\textminus{}}0.332]} & \textbf{0.3247}\, {\footnotesize [\phantom{\textminus{}}0.296, \phantom{\textminus{}}0.353]} & --- & --- \\
 & Decoded-state rule & \textbf{0.3916}\, {\footnotesize [\phantom{\textminus{}}0.378, \phantom{\textminus{}}0.405]} & \textbf{0.4040}\, {\footnotesize [\phantom{\textminus{}}0.388, \phantom{\textminus{}}0.420]} & --- & --- \\
 & Fully observed optimum & \textbf{0.6185}\, {\footnotesize [\phantom{\textminus{}}0.598, \phantom{\textminus{}}0.638]} & \textbf{0.6728}\, {\footnotesize [\phantom{\textminus{}}0.640, \phantom{\textminus{}}0.705]} & --- & --- \\
\midrule

\multirow{4}{*}{\shortstack[l]{\textbf{Fixed}\\\textbf{policies}}} & Minimum action & \textit{baseline} ($0$) & \textit{baseline} ($0$) & \textminus{}0.0289\, {\footnotesize [\textminus{}0.179, \phantom{\textminus{}}0.122]} & \textminus{}0.0068\, {\footnotesize [\textminus{}0.092, \phantom{\textminus{}}0.078]} \\
 & Behavior & \textminus{}0.2305\, {\footnotesize [\textminus{}0.236, \textminus{}0.224]} & \textminus{}0.2215\, {\footnotesize [\textminus{}0.230, \textminus{}0.214]} & \textit{baseline} ($0$) & \textminus{}0.0109\, {\footnotesize [\textminus{}0.096, \phantom{\textminus{}}0.074]} \\
 & Supported random & \textminus{}0.4197\, {\footnotesize [\textminus{}0.424, \textminus{}0.415]} & \textminus{}0.4238\, {\footnotesize [\textminus{}0.427, \textminus{}0.421]} & \textminus{}0.0242\, {\footnotesize [\textminus{}0.175, \phantom{\textminus{}}0.126]} & \textit{baseline} ($0$) \\
 & Maximum action & \textminus{}0.9984\, {\footnotesize [\textminus{}1.000, \textminus{}0.995]} & \textminus{}1.0000\, {\footnotesize [\textminus{}1.000, \textminus{}1.000]} & \textminus{}0.2863\, {\footnotesize [\textminus{}0.437, \textminus{}0.136]} & \textminus{}0.2895\, {\footnotesize [\textminus{}0.374, \textminus{}0.205]} \\
\midrule

\multirow{7}{*}{\shortstack[l]{\textbf{Model-free}\\\textbf{policies}}} & Discrete BCQ & \textminus{}0.1780\, {\footnotesize [\textminus{}0.190, \textminus{}0.166]} & \textminus{}0.1614\, {\footnotesize [\textminus{}0.178, \textminus{}0.145]} & 0.0344\, {\footnotesize [\textminus{}0.116, \phantom{\textminus{}}0.184]} & 0.0625\, {\footnotesize [\textminus{}0.022, \phantom{\textminus{}}0.147]} \\
 & Discrete CQL & \textminus{}0.2728\, {\footnotesize [\textminus{}0.284, \textminus{}0.262]} & \textminus{}0.2495\, {\footnotesize [\textminus{}0.262, \textminus{}0.236]} & 0.0645\, {\footnotesize [\textminus{}0.085, \phantom{\textminus{}}0.214]} & 0.0767\, {\footnotesize [\textminus{}0.008, \phantom{\textminus{}}0.161]} \\
 & Discrete IQL & \textminus{}0.2430\, {\footnotesize [\textminus{}0.255, \textminus{}0.232]} & \textminus{}0.2183\, {\footnotesize [\textminus{}0.236, \textminus{}0.201]} & 0.0505\, {\footnotesize [\textminus{}0.099, \phantom{\textminus{}}0.200]} & 0.0755\, {\footnotesize [\textminus{}0.009, \phantom{\textminus{}}0.160]} \\
 & Discrete XQL & \textminus{}0.2352\, {\footnotesize [\textminus{}0.254, \textminus{}0.215]} & \textminus{}0.1864\, {\footnotesize [\textminus{}0.210, \textminus{}0.163]} & \textminus{}0.0150\, {\footnotesize [\textminus{}0.165, \phantom{\textminus{}}0.135]} & \textminus{}0.0006\, {\footnotesize [\textminus{}0.085, \phantom{\textminus{}}0.084]} \\
 & Behavior cloning & \textminus{}0.2487\, {\footnotesize [\textminus{}0.259, \textminus{}0.239]} & \textminus{}0.2282\, {\footnotesize [\textminus{}0.252, \textminus{}0.205]} & 0.0053\, {\footnotesize [\textminus{}0.144, \phantom{\textminus{}}0.155]} & \textminus{}0.0073\, {\footnotesize [\textminus{}0.092, \phantom{\textminus{}}0.077]} \\
 & Decision Transformer & \textminus{}0.2504\, {\footnotesize [\textminus{}0.260, \textminus{}0.241]} & \textminus{}0.2401\, {\footnotesize [\textminus{}0.260, \textminus{}0.219]} & \textminus{}0.0144\, {\footnotesize [\textminus{}0.164, \phantom{\textminus{}}0.135]} & \textminus{}0.0011\, {\footnotesize [\textminus{}0.086, \phantom{\textminus{}}0.083]} \\
 & Count-blend adapter & \textminus{}0.2652\, {\footnotesize [\textminus{}0.276, \textminus{}0.255]} & \textminus{}0.2419\, {\footnotesize [\textminus{}0.260, \textminus{}0.224]} & 0.0401\, {\footnotesize [\textminus{}0.110, \phantom{\textminus{}}0.190]} & 0.0624\, {\footnotesize [\textminus{}0.022, \phantom{\textminus{}}0.147]} \\
\midrule

\multirow{3}{*}{\shortstack[l]{\textbf{Dreamer}\\\textbf{agents}}} & Dreamer V1 & \textminus{}0.4050\, {\footnotesize [\textminus{}0.420, \textminus{}0.390]} & \textminus{}0.3898\, {\footnotesize [\textminus{}0.412, \textminus{}0.368]} & 0.0298\, {\footnotesize [\textminus{}0.120, \phantom{\textminus{}}0.179]} & 0.0548\, {\footnotesize [\textminus{}0.030, \phantom{\textminus{}}0.139]} \\
 & Dreamer V2 & \textminus{}0.3881\, {\footnotesize [\textminus{}0.407, \textminus{}0.370]} & \textminus{}0.3847\, {\footnotesize [\textminus{}0.413, \textminus{}0.357]} & \textminus{}0.0305\, {\footnotesize [\textminus{}0.180, \phantom{\textminus{}}0.119]} & 0.0369\, {\footnotesize [\textminus{}0.048, \phantom{\textminus{}}0.121]} \\
 & Dreamer V3 & \textminus{}0.4505\, {\footnotesize [\textminus{}0.469, \textminus{}0.432]} & \textminus{}0.4347\, {\footnotesize [\textminus{}0.459, \textminus{}0.411]} & 0.0326\, {\footnotesize [\textminus{}0.117, \phantom{\textminus{}}0.182]} & 0.0284\, {\footnotesize [\textminus{}0.056, \phantom{\textminus{}}0.113]} \\
\bottomrule
\end{tabular*}
\Description{Persistence and learned planners beat minimum action in both controlled sets. Against default fitted behavior, three intervals lie entirely below zero and none above. Seven methods gain under stronger fitted effects.}
\end{table*}

\setcounter{dbltopnumber}{2}
\renewcommand{\dbltopfraction}{0.85}
\begin{table*}[!t]
\centering
\caption{Forced-action state and return ranges at the default effect setting.}
{\footnotesize\raggedright\noindent In the last two columns, only the reward model or only the state update sees the chosen action. The other receives the most common initial action throughout the episode.\par}
\label{tab:camera-action-response}
\footnotesize
\setlength{\tabcolsep}{4pt}
\begin{tabular*}{\textwidth}{@{\extracolsep{\fill}}lcrrrrr@{}}
\toprule
Task & $K$ & \shortstack[r]{One-step state range,\\median / 90th pct.}
& \shortstack[r]{Return range,\\every-step reward}
& \shortstack[r]{Return range,\\primary reward}
& \shortstack[r]{Range share kept,\\reward path only}
& \shortstack[r]{Range share kept,\\state path only} \\
\midrule
Sepsis & 25 & 0.090 / 0.187 & 3.006 ($z=349$) & 0.264 ($z=206$) & 0.883 & 0.228 \\
Respiratory support & 25 & 0.111 / 0.201 & 1.630 ($z=217$) & 1.630 ($z=217$) & 0.933 & 0.122 \\
Shock & 25 & 0.094 / 0.212 & 0.953 ($z=292$) & 0.953 ($z=292$) & 0.872 & 0.161 \\
AKI & 4 & 0.041 / 0.115 & 0.784 ($z=247$) & 0.046 ($z=129$) & 1.286 & 0.494 \\
Heart failure & 2 & 0.014 / 0.058 & 0.359 ($z=169$) & 0.034 ($z=111$) & 0.185 & 1.189 \\
\bottomrule
\end{tabular*}
\par\smallskip
\begin{minipage}{\linewidth}
\footnotesize
$K$ counts supported actions. State ranges hold history fixed over 4,096 behavior episodes per task and are expressed in units of the per-step noise standard deviation. Return ranges span supported constant-action means in reward units, using 16,384 episodes per action with common random numbers. Paired $z$ divides the range by its paired Monte Carlo standard error. Primary rewards follow Table~\ref{tab:tasks}. For each pathway, we divide the return range with that pathway alone by the range with both pathways active. A share above 1 means the range shrinks when both pathways respond. Interactions can shift the sum from 1.
\end{minipage}
\end{table*}
\section{Results}
\label{sec:results}

\subsection{Q1. Forecast accuracy and model selection}
\label{sec:forecast-policy}

Selecting a model by one-step forecast error yielded nearly the same mean return as choosing one at random. The Gaussian ensemble had the lowest one-step validation RMSE among the four candidates in Section~\ref{sec:planners-policies} in all 40 public controlled environments. When each model supplied forecasts to the same four-step planner, the ensemble's policy earned the highest return outright in only 11 of 40 environments.\looseness=-1

All six ties for first occurred in heart failure. All four models tied once, and the causal Transformer and categorical RSSM shared first place in the other five.\looseness=-1

Relative to the best model in each environment, selection by one-step RMSE cost 0.032 in mean normalized return, versus an expected 0.036 for a uniform draw. Calibration error measures how closely forecast intervals attain their nominal coverage. It gave the smallest shortfall (0.022) among the five prespecified criteria (Figure~\ref{fig:uncertainty-overview}C). The two criteria disagreed in ten environments, where calibration error selected the causal Transformer over the ensemble.\looseness=-1

If all four models earned similar returns, even a good selector would gain little. We used 16,384 separate simulated episodes per policy to choose the model with the highest mean return$^{\dagger}$. When we scored the selected policies on independent episodes, choosing by simulated return gave a mean gain over one-step RMSE selection of $+0.031$ [0.018, 0.047] (paired 95\% bootstrap interval over environments within design). The gain was $+0.084$ in heart failure and $+0.051$ in acute kidney injury, versus $+0.003$ to $+0.010$ elsewhere. In those two designs, the choice of model mattered even with the search held fixed.\looseness=-1

With each model fixed, we tuned the penalty for uncertain predictions on validation data to test whether the planner could use its forecasts more effectively. Averaged over the four models, return increased in 32 of 40 environments, with an overall gain of $0.011$ [0.007, 0.016].\looseness=-1

On EHR validation data, forecast performance depended on the horizon. Deterministic GRU-D led at four hours. At 40 hours, only HGB beat persistence on median recursive RMSE across tasks, and median coverage of nominal 90\% predictive intervals fell from 0.89--0.93 to 0.52--0.81 (Figure~\ref{fig:uncertainty-overview}A--B). The forecasts follow recorded actions, whereas a new policy may favor a different sequence.\looseness=-1

\setlength{\aboverulesep}{1.5pt}\setlength{\belowrulesep}{1.5pt}

\begin{table*}[t]
\caption{Six estimators on 21 policies and 64 logs per task or environment.}
{\footnotesize\raggedright\noindent Bold marks lowest error, coverage closest to 90\% and best ordering (chance 0.5). Brackets give 95\% intervals from environment bootstraps within design.\par}
\label{tab:ope-results}
\renewcommand{\arraystretch}{1.0}
\centering\footnotesize\setlength{\aboverulesep}{1.5pt}\setlength{\belowrulesep}{1.5pt}
\begin{tabular*}{\textwidth}{@{\extracolsep{\fill}}lrrrrrr@{}}
\toprule
&\multicolumn{3}{c}{\textbf{Controlled (40 public environments)}} & \multicolumn{3}{c}{\textbf{Default fitted (5 tasks)}}\\
\cmidrule(lr){2-4}\cmidrule(l){5-7}
\textbf{Estimator} & NMAE $\downarrow$ & Coverage (90\%) & Ordering $\uparrow$ & NMAE $\downarrow$ & Coverage (90\%) & Ordering $\uparrow$ \\
\midrule
IS & $3.42\times10^{10}$ & 0.685 & 0.500 [0.494, 0.506] & $1.12\times10^{4}$ & 0.497 & 0.464 \\
DR & $4.89\times10^{8}$ & 0.758 & 0.509 [0.504, 0.514] & $1.61\times10^{3}$ & \textbf{0.656} & 0.522 \\
\addlinespace[1pt]
WIS & 1.365 & \textbf{0.800} & 0.529 [0.521, 0.538] & 7.528 & 0.609 & 0.502 \\
WDR & 0.657 & 0.679 & 0.570 [0.565, 0.575] & 6.238 & 0.525 & 0.523 \\
CWPDIS & \textbf{0.521} & 0.774 & 0.529 [0.518, 0.541] & \textbf{4.645} & 0.506 & 0.462 \\
\addlinespace[1pt]
FQE & 0.745 & 0.112 & \textbf{0.644} [0.634, 0.653] & 6.481 & 0.028 & \textbf{0.535} \\
\bottomrule
\end{tabular*}
\par\smallskip
\begin{minipage}{\linewidth}
\footnotesize
NMAE divides absolute error by the fixed-policy return range. In default fitted simulators this range is only 0.024 for AKI and 0.032 for heart failure, magnifying normalized errors.
\end{minipage}
\end{table*}
\begin{figure*}[t]
\centering
\includegraphics[trim=0 4bp 0 3bp,clip,width=1.00\textwidth]{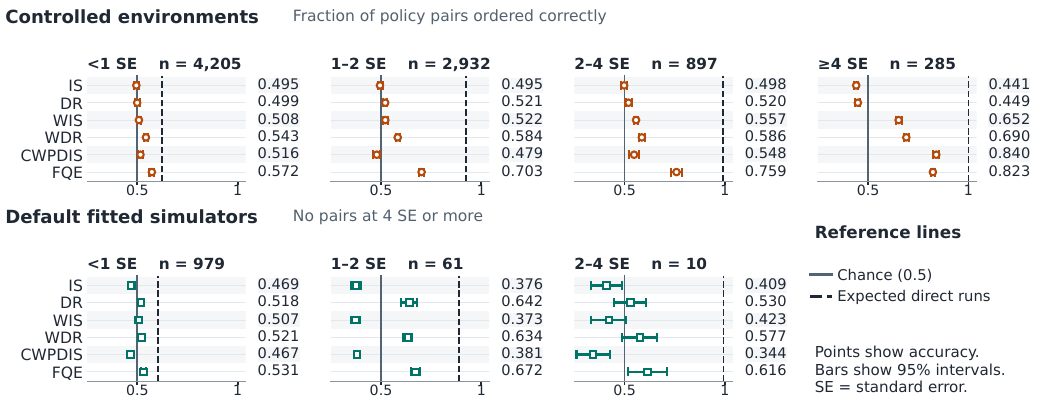}
\caption{Ordering accuracy by return gap.}
{\footnotesize\raggedright\noindent For episode return standard deviations $s_i,s_j$, we divide the absolute gap from the runs in Table~\ref{tab:budget} by $\sqrt{(s_i^2+s_j^2)/256}$, the standard error at a hypothetical 256 episodes per policy. Dashed lines average the expected accuracy of direct runs within each bin under a normal approximation (Appendix~\ref{app:ope-details}). Each $n$ counts pairs once per task or environment. Within each bin we average accuracy over 64 logs, then across fitted tasks. For controlled environments we average over logs, then over environments within each design and finally over designs. Each average gives equal weight to nonempty groups. Bins exclude their upper endpoints. We omit absolute return gaps $\le 10^{-12}$ here, while Table~\ref{tab:ope-results} omits only exact ties for controlled environments. Bars show 95\% bootstrap intervals (2,000 draws of environments within design or fitted logs within task). Some bars are narrower than the markers.\par}
\label{fig:ope-accuracy}
\Description{Controlled environments contribute 4,205, 2,932, 897 and 285 untied pairs in increasing gap bins. Default fitted tasks contribute 979, 61, 10 and zero.}

\end{figure*}

\subsection{Q2. Action support over full episodes}
\label{sec:records}

Across the five tasks, the median $\mathrm{ESS}/N$ for policies other than behavior ranged from 0.00031 to 0.00108, equivalent to about 3 to 11 effective episodes per 10,000 recorded episodes (Figure~\ref{fig:retrospective-ope-diagnostics}B).\looseness=-1

For behavior cloning, trained to imitate clinicians, $\mathrm{ESS}/N$ ranged from 0.00028 to 0.00106 across tasks. In respiratory support the clinician model favored a few actions per step, yet full-episode $\mathrm{ESS}/N$ was only 0.00039 (Figure~\ref{fig:retrospective-ope-diagnostics}A--B). Even if both policies favor the same actions, slight differences in their probabilities can compound as the ratios multiply over an episode. We ran policies in simulation to compare returns without relying on these weights.\looseness=-1

\subsection{Q3. Sources of policy gains}
\label{sec:policy-results}

\emph{Controlled environments.} On both public and fresh draws, all seven planners, including persistence, beat minimum action, the best fixed policy (Table~\ref{tab:policy-gains}). The model-free and Dreamer policies scored below minimum action and did not receive the reward and termination functions or the history decoder available to the planners.\looseness=-1

To measure what the learned forecast added, we kept the search and all other inputs fixed. On public draws the planner gained $+0.091$ over minimum action with persistence, which still lets it account for intensity and switching costs. With the Gaussian ensemble it gained $+0.095$, a difference$^{\dagger}$ of $+0.004$ [$-0.013$, $+0.019$] (Figure~\ref{fig:uncertainty-overview}D1).\looseness=-1

The four-step oracle knew the true dynamics but inferred severity and subtype. It recovered 51\% of the fully observed optimum's gain over minimum action. The decoded-state rule recovered 63\% of that gain without search (Appendix~\ref{sec:pomdp-family}).\looseness=-1

Increasing the search budget$^{\dagger}$ from 64 to 512 candidate sequences halved the gap between the oracle and the decoded-state rule. With the same state estimate and exact dynamic programming, the oracle came within 0.008 of the rule in normalized return. This suggests that the search procedure could account for much of the gap even when the planner knows the true dynamics.\looseness=-1

\emph{Fitted simulators.} Persistence led at the default and weaker settings, although no method had a positive lower bound over behavior (Appendix Table~\ref{tab:fitted-settings}). At default weights, the ensemble trailed persistence by 0.308 on average$^{\dagger}$ (Figure~\ref{fig:uncertainty-overview}D2). We could not determine why the ensemble fell behind persistence. In the stronger setting, all seven planners beat supported random, the best fixed policy. Estimated gains ranged from $+0.271$ to $+0.448$ for learned planners and were $+0.149$ for persistence.\looseness=-1

\begin{samepage}Although persistence predicts the same measurements for every action, the planner can still distinguish actions because its reward predictor takes the action itself as an input. In a separate diagnostic, we varied the action in the simulator itself to test how its measurements and rewards responded at the default weights (Table~\ref{tab:camera-action-response}). Holding history fixed, we compared the highest and lowest predictions for the next measurement across supported actions. The median gap was small in every task, ranging from 0.014 to 0.111 standard deviations of the simulator noise.\par\end{samepage}

For each task we compared mean returns across policies that repeat one action throughout an episode. We measured the range from worst to best, then repeated the comparison with the state update fixed to the most common initial action. Varying the action only in the reward model preserved 87\% to 93\% of the range in sepsis, respiratory support and shock, but just 18.5\% in heart failure. In AKI the range narrowed when both pathways responded, leaving the reward-only range at 128.6\% of the full range. In respiratory support, the median one-step range was only 0.111 standard deviations of simulator noise, yet mean returns across constant actions spanned 1.630 reward units under the primary reward.

\subsection{Q4. Ranking policies from logged decisions}
\label{sec:ope-results}

We used independent runs of 21 policies to check how often six estimators identified the better policy from logs (Table~\ref{tab:ope-results}). FQE ranked pairs most accurately in both settings, at 64.4\% in public controlled environments and 53.5\% in default fitted simulators. CWPDIS had the lowest normalized mean absolute error in both.\looseness=-1

To gauge how often direct runs could distinguish the policies, we considered a hypothetical budget of 256 episodes per policy, matching the size of one OPE log. We divided each gap measured in the larger runs (Table~\ref{tab:budget}) by its expected standard error at this smaller budget (Figure~\ref{fig:ope-accuracy}).\looseness=-1

In default fitted simulators, 93\% of policy pairs (979 of 1,050) differed by less than one such standard error. At 256 episodes per policy, we would expect direct runs to rank only about 60\% of these close pairs correctly (Appendix~\ref{app:ope-details}). Across all pairs the six estimators achieved 0.46 to 0.54 accuracy.\looseness=-1

In the public controlled environments, 50.5\% of pairs fell below one standard error. At the other extreme, 285 pairs across 19 environments and three designs differed by at least four standard errors. FQE and CWPDIS each ordered over 80\% of these pairs correctly. IS and DR each ordered fewer than half correctly.\looseness=-1

The same two estimators, IS and DR, agreed most closely when ranking 11 policies in clinical records (median Kendall $\tau_b=0.89$ across tasks, Figure~\ref{fig:retrospective-ope-diagnostics}C). Because IS and DR share importance weights, their agreement measures consistency and provides little independent evidence of accuracy.\looseness=-1

\begin{samepage}Although FQE ranked policy pairs most accurately in both settings, its nominal 90\% intervals covered only 11.2\% of reference returns in public controlled environments and 2.8\% in default fitted simulators. In the controlled environments, squared bias accounted for 0.89 of FQE's mean squared error$^{\dagger}$. Resampling the logged episodes can capture variation from sample to sample while missing an error that persists across samples. The mean half-width of the bootstrap intervals was about a tenth of the mean absolute bias.\par\end{samepage}

\subsection{Recommendations for benchmark users}

An improvement over a fixed policy could come from the forecast or the search. We recommend varying one at a time and choosing the comparison or metric that matches the claim (Table~\ref{tab:guide}).

\noindent\begin{minipage}{\linewidth}
\captionof{table}{Comparisons by research goal.}
\label{tab:guide}
\footnotesize
\setlength{\tabcolsep}{3pt}
\renewcommand{\arraystretch}{1.0}
\begin{tabular}{@{}p{.235\linewidth}p{178.47769pt}@{}}
\toprule
\raggedright \textbf{Goal} & \raggedright \textbf{Recommended comparison or metric} \tabularnewline
\midrule
\raggedright Select a forecast & \raggedright Gain over persistence with the same search. \tabularnewline
\raggedright Check support & \raggedright Full-episode $\mathrm{ESS}/N$ for each policy. \tabularnewline
\raggedright Measure gains & \raggedright Gain over the best fixed policy in each setting. \tabularnewline
\raggedright Test search & \raggedright Oracle vs. decoded-state rule as search budget varies. \tabularnewline
\raggedright Evaluate OPE & \raggedright Report ranking accuracy by return gap, return error and interval coverage. Agreement in records measures consistency only. \tabularnewline
\bottomrule
\end{tabular}
\Description{Five rows connect model selection, episode support, policy gains, search and off-policy evaluation to the relevant comparisons.}
\end{minipage}

A wider search narrowed the oracle's gap to the decoded-state rule. A longer horizon could capture delayed effects, but the same search budget would have to cover more possible sequences. For FQE, the small bootstrap intervals relative to the bias suggest testing whether bias correction improves coverage while preserving ranking accuracy.

\section{Reproducibility and Access}
\label{sec:reproducibility}

The \href{https://github.com/cys1102/ehrdyn}{\textcolor{ehrlink}{EHRDyn repository}} provides MIT-licensed code and a \href{https://github.com/cys1102/ehrdyn/blob/main/PAPER_ARTIFACT.md}{\textcolor{ehrlink}{guide to running the benchmark}}. With \href{https://pypi.org/project/ehrdyn-icu/}{\textcolor{ehrlink}{\texttt{ehrdyn-icu} 2.4.6}}, researchers can reproduce the reference returns on a CPU for the four fixed policies, the decoded-state rule, the oracle planner and the fully observed optimum. The \href{https://ehrdyn.github.io}{\textcolor{ehrlink}{leaderboard}} reports metrics separately, including policy gain, OPE return error and ordering accuracy.\looseness=-1

Rebuilding the five tasks and fitting simulators requires MIMIC-IV access. The \href{https://github.com/cys1102/ehrdyn/tree/main/paper_artifact/kdd2027}{\textcolor{ehrlink}{research code}} covers model training, fitted simulations and off-policy evaluation.\looseness=-1

\paragraph{Ethics and intended use.}
We do not redistribute MIMIC-IV data. We designed EHRDyn for nonclinical evaluation of dynamics models, policies run in simulators and OPE methods. Recorded action labels and proxy rewards may reflect documentation, treatment and demographic biases in the source data. The benchmark does not support treatment recommendations, causal-effect estimation, autonomous clinical decisions or subgroup-fairness claims.\looseness=-1

\section{Limitations and Scope}

All clinical records come from MIMIC-IV, and we used every split during development, leaving no sealed test set. With one fitted simulator architecture per task, the sensitivity of policy rankings to that choice remains unknown. The fitted responses reflect observational associations, and returns describe performance within each simulator.

The controlled designs share a single target-action structure and response strength ($\rho=2.4$). Training budgets vary by method and do not equalize compute (Appendix~\ref{app:experiment-settings}).\looseness=-1

Action counts, timing and reward forms match across settings. Observations, dynamics and the specific reward terms vary, so cross-setting differences cannot isolate a single mechanism.\looseness=-1

\section{Conclusion}

For the patient with sepsis, one model might predict that blood pressure will recover without a vasopressor while another predicts it will stay low. The planner may then choose differently even if the models agree on the response to treatment. EHRDyn tests how much that choice of model matters by running the resulting policies in simulation.

In public controlled environments the planner gained little on average when we replaced persistence with the most accurate one-step forecaster. With stronger fitted effects, all six learned planners had higher point estimates of mean return than persistence. We recommend reporting forecast error alongside the change in return over persistence under the same search, with uncertainty for that comparison.\looseness=-1

A ranking from logs also needs an independent check. Under default fitted settings most pairs would fall within one standard error at a hypothetical 256 direct episodes per policy. An ordering error on such a pair tells us little about the estimator on its own. Benchmarks should report how reliably direct runs separate policies at a stated budget, then give ordering accuracy by return gap alongside return error and interval coverage.

\begin{acks}
We used generative AI tools to help write and polish portions of the manuscript, assist with coding, and conduct simulated manuscript reviews.
\end{acks}

\bibliographystyle{ACM-Reference-Format}
\bibliography{references}

\appendix
\setcounter{dbltopnumber}{2}
\section*{Appendix}

\input{appendix}

\end{document}

%% file: appendix.tex
\appendix
\section{Task Definitions}\label{app:task-contracts}

\noindent\textbf{Time grid.} Three bins in one ICU stay cover history $[t-4,t)$, exposure $[t,t+4)$ and observed forecast targets $[t+4,t+8)$ in hours. Follow-up allows eleven decisions in 48 hours. Respiratory support and heart failure (HF) omit the first, leaving ten.\looseness=-1

\noindent\textbf{Cohorts.} For sepsis and HF we require an ICU stay of at least 24 hours, demographics and discharge time in MIMIC-IV v3.1. We exclude stays that meet the sepsis criteria from HF. For the other cohorts we require valid hospital admission and ICU times (Table~\ref{tab:tasks}).
\textit{Sepsis.} The Sepsis-3-based criteria use the maximum observed Sequential Organ Failure Assessment (SOFA) proxy ($\ge 2$) from 24 hours before to 48 hours after suspected infection onset, excluding the upper endpoint. We require neither a pre-infection baseline nor observations from two or more SOFA domains. A blood culture must occur within 72 hours before or 24 hours after antibiotic prescription. No antibiotic-free period is required.
\textit{Shock.} Hypotension requires systolic pressure below 90 or MAP below 65 mmHg at two distinct times in the same four-hour bin aligned to ICU admission. Entry is the earlier of vasopressor start and one microsecond after the second low reading. The offset keeps that reading in the pre-action history.
\textit{Acute kidney injury (AKI).} The approximate KDIGO criteria require a creatinine rise of at least 0.3 mg/dL within 48 hours or a level at least 1.5 times the seven-day minimum. Initiation of renal replacement therapy (RRT), including continuous RRT, also qualifies.\looseness=-1

\noindent\textbf{Actions.} The five-level axes in Table~\ref{tab:tasks} use no exposure and four positive-exposure training quartiles. Section~\ref{sec:planners-policies} defines eligible actions in each setting. In AKI, the recorded four-hour label is $D+2R$, where $D$ indicates diuretic use and $R$ indicates recorded renal replacement therapy in that interval.\looseness=-1

\noindent\textbf{Rewards.} Terminal rewards in Table~\ref{tab:tasks} are zero before termination. The recorded-death proxy counts deaths in hospital or recorded within 90 days after discharge. Respiratory support and shock score steps where the reward measurements are observed.\looseness=-1

\noindent\textbf{Alternative rewards.} Alternatives use lactate change for sepsis and shock, SpO$_2$ alone for respiratory support, creatinine change for AKI, and urine-output change, creatinine increase, and hypotension for HF.\looseness=-1

\noindent\textbf{Features.} The five tasks share \href{https://github.com/cys1102/ehrdyn/blob/main/src/kdd2027_benchmark/current_five_task/contracts.py\#L38-L53}{\textcolor{ehrlink}{33 time-varying variables}}, including blood pressure, creatinine and urine output. We track a mask and time since observation for each variable. Prior observations or training means fill gaps.\looseness=-1

\section{Evaluation Protocol}\label{app:experiment-settings}

\noindent\textbf{Splits.} We hash subject IDs for the split in Section~\ref{sec:splits}. Both validation splits check fitted simulators.

\noindent\textbf{Controlled training.}\label{app:training}
Staged training uses one run (width 32, learning rate 0.001, batch size 256). We check at epochs 25, 50, 100 and 200 or after 10 epochs without improvement from epoch 25 onward. We stop when validation gains and policy divergence are both small, restoring the best validation checkpoint. XQL runs for 200 epochs. Dreamer V1--V3 use width 64, 100 world-model and 100 actor epochs and imagination horizon 5. HGB uses at most 50 boosting iterations. Persistence requires no training.\looseness=-1

On ten fresh environments, 286 of 310 runs stopped early. Only discrete BCQ (9 of 30) and the causal Transformer (15 of 30) reached 200 epochs. We tune $\lambda\in\{0,0.01,0.05,0.1,0.2\}$ and the transformation by validation return. For single models we use predictive scale divided by its validation median or its validation percentile rank. For the ensemble we use within-member, between-member or total variance divided by its validation median. We add $10^{-8}$ to each median denominator. For Section~\ref{sec:forecast-policy}, we omitted each of three seeds in turn from non-ensemble selection means. Gains over RMSE selection ranged from $+0.026$ to $+0.029$ with the ensemble and scoring runs fixed.\looseness=-1

\noindent\textbf{Retrospective checks.} Training tertiles of the mean of sign-aligned standardized vitals and labs define severity groups. Supported actions occur in at least 50 distinct training patients in the group. If no action qualifies, we apply the same threshold across the task. For $K$ actions the rule in Figure~\ref{fig:retrospective-ope-diagnostics}C maps low, middle and high severity to $0,\lfloor K/2\rfloor,K-1$, choosing the nearest supported index (lower on ties). Outputs must be finite, well formed and within budget. Each ratio is capped at 20, but episode weights can exceed 20.\looseness=-1

\noindent\textbf{Controlled precision.} We divide errors and standard errors (SEs) by the theoretical simulator return range. Stopping below the cap requires SEs at most 0.0025 for returns and 0.0035 for paired differences against behavior, the fully observed optimum and the current best of minimum, maximum, supported random and the decoded-state rule. For minimum, maximum, supported random and the optimum, absolute error against the exact return must be $\le\max(0.005,3\,\mathrm{SE})$.\looseness=-1

\noindent\textbf{Search initialization.} Controlled search starts with fresh measurements for each severity and subtype. To infer severity the planner removes subtype offsets, reverses signs for features that decrease with severity, averages, rescales and rounds to 0--4. Fitted search uses $k$-means (Section~\ref{sec:planning}). Each cluster uses within-cluster training means, median measurement ages and majority masks. Empty clusters use the encoder mean with all features fresh and observed.\looseness=-1

\subsection{Return scales and OPE metrics}\label{app:ope-details}

Table~\ref{tab:normalizations} defines the metrics. Gains use each setting's best fixed policy (Section~\ref{sec:references-metrics}, Tables~\ref{tab:policy-gains} and~\ref{tab:fitted-settings}).\looseness=-1

\begin{table}[!tb]
\centering
\caption{Policy and OPE metrics across environments. Arrows indicate preferred directions.}
\label{tab:normalizations}
\footnotesize
\setlength{\tabcolsep}{3pt}
\begin{tabular}{@{}p{.25\linewidth}p{174.86063pt}@{}}
\toprule
Quantity & Definition \\
\midrule
Normalized return & $(R-R_{\min})/(R_{\max}-R_{\min})$ ($\uparrow$) \\
NMAE & Mean $|\widehat R-R|$ divided by $R_{\max}-R_{\min}$ ($\downarrow$) \\
Cov90 & Fraction of 90\% intervals covering the reference return (closer to 0.90 preferred) \\
Pairwise ordering & Fraction of untied measured pairs correctly ordered ($\uparrow$, chance is 0.5) \\
\bottomrule
\end{tabular}
\end{table}

We average ordering accuracy over 64 logs, then over tasks or environments (Section~\ref{sec:references-metrics}).\looseness=-1

OPE intervals use 500 whole-episode bootstrap refits. Controlled gains use 10,000 within-design environment resamples for both sets. Selection losses in Figure~\ref{fig:uncertainty-overview}C use 20,000. Fitted gains use 95\% unpaired Monte Carlo intervals across the five tasks (Table~\ref{tab:fitted-settings}). For Figure~\ref{fig:uncertainty-overview}D2, divide each mean return’s standard error by its task’s fixed-policy range. The 95\% half-width is 1.96 times the root sum of squares across both policies and all five tasks, divided by five. In Figure~\ref{fig:ope-accuracy}, $d$ is the absolute return gap divided by $\sqrt{(s_i^2+s_j^2)/256}$, using episode return standard deviations $s_i,s_j$. Under a normal approximation the probability of a correct ordering is $\Phi(d)$. Dashed lines show bin averages.\looseness=-1

\section{Fitted Simulators}\label{sec:ehr-fitted-simulator}

An action can change both the predicted next state and the reward for the current context. The GRU-D transition model decays missing inputs and the hidden state with elapsed time and predicts a Gaussian change. The simulator’s reward head takes the current values, masks, observation ages and action directly. Training combines Gaussian losses for observed next values and rewards with prediction losses for masks, actions and termination.

Within each task, salted SHA-256 modulo 100 assigns training subjects (Appendix~\ref{app:experiment-settings}) to buckets 0--79 for fitting the Gaussian recurrent source model and 80--99 for calibrating correlated noise, missingness, action frequencies, episode length, and termination. The source model freezes after validation selection. Disjoint seeds generate the batches in Table~\ref{tab:budget}, plus 2,048 episodes for context fitting.\looseness=-1

Continuous feature $j$ uses calibrated next-step target mean $\mu$ and standard deviation $\sigma$.
\begin{align*}
z_{t+1}={}&w_c\,\operatorname{clip}\!\left(\frac{x_t-\mu}{\sigma},-4,4\right)\\
&+w_l\!\left[\tanh\!\left(\frac{(\hat{x}_{t+1}-x_t)-c_\Delta}{s_\Delta}\right)-c_l\right]\\
&+\sqrt{1-w_c^2-w_l^2}\,(L\epsilon_t)_j,\\
x_{t+1}={}&\mu+\sigma z_{t+1}.
\end{align*}
Feature bounds clip $x_{t+1}$. History and action determine $\hat{x}_{t+1}$, the predicted mean. Calibrated changes $\hat{x}_{t+1}-x_t$ have mean $c_\Delta$ and standard deviation $s_\Delta$ (floor 0.05). Subtracting the calibrated tanh mean $c_l$ centers learned change at zero. $L$ is the Cholesky factor of calibrated feature correlation. $\epsilon_t$ is standard normal noise. Binary features are resampled from predicted probabilities.

Table~\ref{tab:fitted-settings} gives the task-specific weights for the three calibration settings.

Table~\ref{tab:camera-action-response} varies the action for $\hat{x}_{t+1}$ or for the reward or outcome model, holding the other input fixed. Sepsis, AKI, and HF sample terminal $\pm1$ rewards with the clipped outcome prediction as mean. Their every-step variants sample from the same model at each active step. Respiratory support and shock always use current context and action.\looseness=-1

\begin{table}[tb]
\centering
\caption{Primary-reward policy and OPE results in fitted simulators. Of the 17 non-fixed methods, exactly the seven planners (persistence and the six learned world models) have intervals above zero in the stronger setting. Mean normalized return across five tasks determines policy ranks.}
\label{tab:fitted-settings}
\footnotesize
\setlength{\tabcolsep}{2.5pt}
\begin{tabular}{@{}lccc@{}}
\toprule
Effect setting & Default & Weaker & Stronger \\
Weights $(w_c,w_l)$ & $(0.55,0.20)$ & $(0.35,0.10^{*})$ & $(0.85,0.40^{*})$ \\
\midrule
Best fixed policy & Behavior & Behavior & Supported random \\
Best non-fixed method & Persistence & Persistence & Single-Gauss.\ GRU-D \\
Gain over best fixed & $+0.147$ & $+0.190$ & $+0.448$ \\
\quad 95\% interval & $[-0.003,0.297]$ & $[-0.029,0.408]$ & $[0.364,0.533]$ \\
Interval above 0 & 0 of 17 & 0 of 17 & 7 of 17 \\
\midrule
Lowest NMAE & CWPDIS 4.645 & CWPDIS 6.170 & CWPDIS 2.740 \\
Cov90 closest to 0.90 & DR 0.656 & DR 0.630 & DR 0.692 \\
Best pairwise ordering & FQE 0.535 & FQE 0.511 & DR 0.535 \\
\bottomrule
\end{tabular}
\par\smallskip
\begin{minipage}{\linewidth}
\scriptsize
\({}^{*}\)For weaker effect, $w_l$ is 0.20 in shock and 0.15 in heart failure. For stronger effect, $w_l$ is 0.30 in acute kidney injury. Single-Gauss.\ GRU-D denotes the single-Gaussian GRU-D planner. NMAE of 2.7 to 6.2 implies errors several times the fixed-policy return range.
\end{minipage}
\end{table}

\balance
\section{Controlled Environments}\label{sec:pomdp-family}

The policy must infer which action is likely to improve the hidden state and weigh that improvement against treatment costs. Severity $X_t\in\{0,\ldots,4\}$ increases as health worsens. Severity and subtype $Z\in\{0,1,2\}$ determine the target action, projected to the nearest supported action.\looseness=-1

The previous and current match scores $d_{t-1}$ and $d_t$ subtract mean squared action-target mismatch from~0.5. We combine them as $s_t=\rho(0.55d_{t-1}+0.45d_t)$.

With response strength $\rho=2.4$, the softmax logits for moving down, staying, or moving up are $(-0.45+s_t,0.65,-0.45-s_t)$. Clipping keeps severity in $\{0,\ldots,4\}$. Varying targets make maximum action suboptimal.\looseness=-1

Feature values depend on severity, subtype, and Gaussian noise. Observation probabilities depend on severity, the previous mask, observation age, and the previous action, with clipping to $[0.02,0.99]$.

All designs charge per-step treatment burden $-0.03I_t^2$ and toxicity $-0.035(1-X_t/4)I_t^2$, where $I_t$ is the mean action coordinate. Switching costs $-0.02$ times the mean absolute coordinate change. Sepsis, AKI, and HF add one terminal reward ($-1$ for the outcome event, $+1$ otherwise). Its event probability is $\operatorname{sigmoid}(b+0.7(X_t-2))$. When the target measurement is available, respiratory support and shock add $\sqrt{v/1.01}(s+0.1\tanh(q))$. Here $v$ is the task's target reward variance, $s$ is an independent fair sign and $q=\rho d_t$ uses the current action's match score. Episodes allow up to 11 decisions at discount 0.99.\looseness=-1

Within each design, draws share action counts, reward forms (Table~\ref{tab:tasks}), termination hazards and behavior-policy parameters. Calibration targets action frequencies, switching, missingness, episode lengths, termination and rewards. Each of eight public draws samples subtype prevalence from $\operatorname{Dirichlet}(5,7,5)$ and feature offsets uniformly from $[-0.025,0.025]$. For terminal rewards, each draw sets $b$ to match the task's target outcome prevalence. Table~\ref{tab:policy-gains} compares 40 public and 10 fresh draws (8 and 2 per design).

The behavior policy mixes a transition matrix calibrated to recorded action frequencies and switching with a distribution conditioned on 64 observed-context bins (weight 0.35).\looseness=-1

Over 16,384 episodes per environment, construction limits are 0.08 for action-frequency total variation, 0.05 for switching error, 0.035 for missingness error and 0.04 for early termination error. We check observation overlap, delayed effects, costs, toxicity, switching, subtype reversal, agreement with exact dynamic programming, valid probabilities and at most one terminal reward. On separate episodes the decoded-state rule (Table~\ref{tab:policy-gains}) must use multiple actions and beat minimum action, maximum action and supported random by more than 0.002 with a paired 95\% lower bound above zero. Its rank against the oracle is unrestricted. The fully observed optimum must beat those three fixed policies and a hidden-state severity rule by more than 0.01. All 40 public and ten fresh draws passed at construction without any replacements.

\noindent\textbf{Scoring implementation.} For respiratory support and shock, reward noise signs alternated across the batch at construction. Scoring samples each sign independently per episode and step. All 50 environments also passed the full construction checks under the scoring implementation with independent reward noise.

Calibration leaves conditional, joint, and temporal fidelity and clinical representativeness untested.